\documentclass[conference]{IEEEtran}
\usepackage{times}

\usepackage[numbers,sort&compress]{natbib}
\usepackage{amsmath}
\usepackage{amssymb}
\usepackage{booktabs}
\usepackage{microtype}
\usepackage{graphicx}
\usepackage{stfloats}
\usepackage[checkfloat]{flushend}
\usepackage{xcolor}
\usepackage[bookmarks=true,hidelinks]{hyperref}
\hypersetup{
  pdftitle={CodeScaff: From Agent-Written Programs to Zero-Shot Mobile Bimanual Visuomotor Policies},
  pdfauthor={Jinhe Tang, Yuhao Wei, Ruixiao Dai, Yanan Zhou, Weiming Zhi},
}
\newcommand{\method}{CodeScaff}
\newcommand{\phead}[1]{\par\noindent\textbf{#1}}

\renewcommand{\thetable}{\arabic{table}}
\newcommand{\tabletitle}[1]{%
  \refstepcounter{table}%
  {\raggedright\footnotesize \textbf{Table~\thetable:} #1\par}%
  \vspace{3pt}
}
\newlength{\numwidth}
\newcommand{\numcell}[2]{\settowidth{\numwidth}{\normalfont #1}\makebox[\numwidth][r]{#2}}
\newcommand{\tworates}[2]{\numcell{00.0}{#1}\kern.07em/\kern.07em\numcell{00.0}{#2}}
\newcommand{\rates}[2]{\numcell{100.0}{#1}\,/\,\numcell{00.0}{#2}}
\newcommand{\scores}[2]{\numcell{100.0}{#1}\,/\,\numcell{100.0}{#2}}
\newcommand{\gains}[2]{\numcell{+00.0}{#1}\,/\,\numcell{+00.0}{#2}}
\begin{document}

\title{\method{}: From Agent-Written Programs to Zero-Shot Mobile Bimanual Visuomotor Policies}
\author{\IEEEauthorblockN{Jinhe Tang, Yuhao Wei, Ruixiao Dai, Yanan Zhou, Weiming Zhi}
\IEEEauthorblockA{\small The University of Sydney\\
\small Project and code website: {\urlstyle{tt}\textcolor{blue}{\url{https://aus.bot/research/CodeScaff/}}}}}

\maketitle
\IEEEpeerreviewmaketitle

\flushbottom
\setlength{\parskip}{0pt}

\begin{abstract}
Coding agents can write programs for robotic manipulation, but these programs often rely on precise object poses and struggle to recover when a grasp slips or an object moves unexpectedly. We present \method{}, a framework that uses agent-written programs as temporary scaffolds for reinforcement learning. A teacher starts from intermediate states of successful program executions. It imitates a program action only when the critic predicts a higher return than for the teacher's own action. We then train a visuomotor student on teacher demonstrations and corrective actions at states the student visits. Across ten simulated tasks under physical randomization, the learned teachers achieve a mean success rate of 95.9\%, compared with 21.9\% for the original programs. We deploy the students on a mobile bimanual robot without further training. The robot extracts a pin, hangs a ring, inserts a peg, and flips a crate. It also carries a bar with both hands to fit it into a slot and uses a hook to pull a cube from a rack. Teacher corrections improve real-world success over behavior cloning alone on all six tasks.
\end{abstract}

\section{Introduction}
\label{sec:intro}

Recent advances in large language models have enabled coding agents to generate robot manipulation programs from natural language instructions.
Code as Policies~\cite{liang2023code} and Graph-as-Policy~\cite{chen2026gap} illustrate how coding agents can combine perception, motion planning, and control to solve a range of manipulation tasks in simulation and on real robots.
These programs often use an object's position and orientation to determine where to grasp it and call a motion planner to generate a trajectory.
However, execution may deviate from the plan. For example, the program may rely on an inaccurate estimate of the object's pose, or the object may move unexpectedly on contact.
While coding agents can generate the sequence of actions needed to complete a task, they often struggle to anticipate the many situations that can arise during execution and write code that adjusts the actions accordingly.

Reinforcement learning (RL) offers a natural way to address this challenge.
Through trial and error in simulation, we can train policies that adjust their actions and recover from execution errors~\cite{torne2024rialto}.
However, training such policies from scratch for complex manipulation tasks often requires extensive interaction with the environment~\cite{rajeswaran2018dapg,tao2024rfcl}.
In addition to learning how to execute individual actions precisely, a policy must discover which actions to take and in what order to complete the task.
Exploration becomes more difficult as the number of steps grows~\cite{nair2018overcoming}.
One way to ease exploration is to use successful task trajectories to guide training~\cite{nair2018overcoming,rajeswaran2018dapg,tao2024rfcl}.
We observe that coding agents can generate such trajectories relatively easily in simulation~\cite{chen2025robotwin2}, as they only need to write programs that succeed when execution proceeds as planned.
This observation motivates us to use agent-generated programs as temporary scaffolds for policy learning.
They guide exploration during training and are unnecessary at deployment.

\begin{figure}[t!]
  \centering
  \includegraphics[width=\linewidth,trim=1bp 1bp 1bp 1bp,clip]{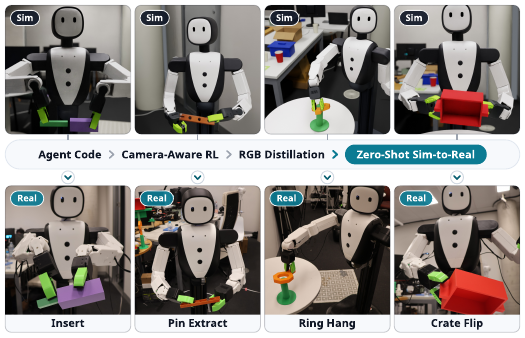}
  \caption{\textbf{From programs to real robots.} Policies trained in simulation (top) transfer directly to the real robot.}
  \label{fig:overview}
\end{figure}

We therefore introduce \method{}, a framework that uses agent-generated programs to learn manipulation skills that surpass the capabilities of the original programs and transfer to real robots (Fig.~\ref{fig:overview}). In simulation, coding agents can use precise object positions and orientations to write these programs. We run the programs and use the successful trajectories they generate to guide the training of an RL policy. Since real robots typically rely on vision to locate objects, we train a visuomotor policy that maps onboard RGB images and robot state to actions by imitating the RL policy. The RL policy can use an object's position even when the robot cannot see it, which makes its actions harder to imitate. To aid imitation, we reward the RL policy for keeping task-relevant objects in view. However, the visuomotor policy may still encounter situations absent from the demonstrations. In such cases, the RL policy shows it how to continue the task. The resulting policy can be deployed on real robots without further training.

Our main contributions are as follows:
\begin{itemize}[\topsep=0pt\partopsep=0pt\itemsep=0pt\parsep=0pt]
  \item We introduce \method{}, a framework that uses programs generated by coding agents as temporary scaffolds for learning robotic manipulation skills.
  \item We train RL policies to keep task-relevant objects in view and guide visuomotor policies to recover from their own mistakes.
  \item Our teachers outperform the programs on all ten tasks. The students transfer zero-shot to a real mobile bimanual robot.
\end{itemize}

\begin{figure*}[t]
  \centering
  \includegraphics[width=\linewidth]{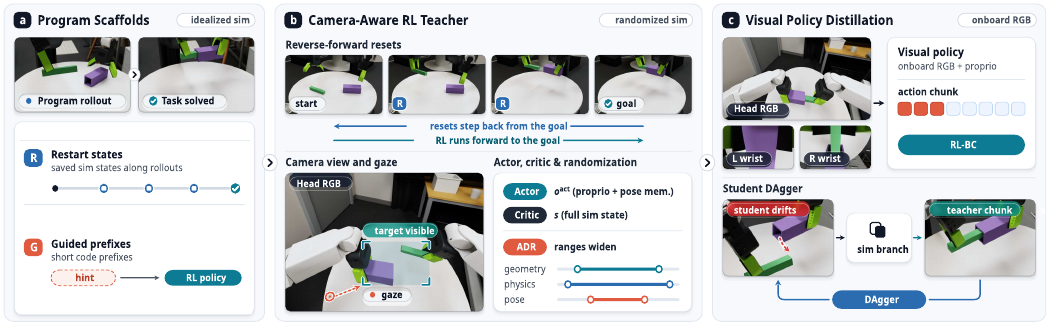}
  \caption{\textbf{\method{} overview.} Program scaffolds (a) guide training of the RL teacher (b), which provides demonstrations and corrections for the student (c).}
  \label{fig:mechanisms}
\end{figure*}

\section{Related Work}
\label{sec:related}

\noindent\textbf{Program synthesis and simulation data pipelines.}
MimicGen~\cite{mandlekar2023mimicgen} adapts human demonstrations to new scenes, while RoboTwin 2.0~\cite{chen2025robotwin2} executes generated programs for bimanual tasks.
Real2Worlds2Real~\cite{gu2026real2worlds2real} uses an agent to build diverse simulated scenes from real observations and refine policies using rollout feedback.
Code as Policies~\cite{liang2023code} composes primitives in code, whereas Graph-as-Policy (GaP)~\cite{chen2026gap} organizes perception, planning, and control into stage graphs.
\method{} uses restart states and short action sequences from successful GaP rollouts to guide RL.

\phead{Bootstrapping RL from imperfect priors.}
Reverse-forward curriculum learning~\cite{tao2024rfcl} uses demonstration states to initialize RL rollouts. FlashRFCL~\cite{choi2026flashrfcl} combines demonstration resets with FlashSAC~\cite{kim2026flashsac}, while jump-start RL uses a guide policy to begin rollouts~\cite{uchendu2023jsrl}.
Demonstration-augmented policy gradients (DAPG) gradually downweight imitation~\cite{rajeswaran2018dapg}, residual RL learns controller corrections~\cite{johannink2019residual}, and ExpertGen trains RL experts from imperfect priors~\cite{xu2026expertgen}.
\method{} uses intermediate states to initialize rollouts. A Q-filter~\cite{nair2018overcoming} applies the imitation loss only when the critic favors the scripted action over the policy action.

\phead{Camera-aware teachers and visuomotor recovery.}
Teachers relying on unobservable object poses hinder imitation~\cite{kim2025unrealizable}. Prior work constrains teacher observability~\cite{an2026egopush} or uses active gaze~\cite{kerr2025eyerobot}.
Recovery methods include state respawning~\cite{zheng2026rewind}, operator intervention~\cite{tang2026autointervene}, and Dataset Aggregation (DAgger).
Since identical physical states can have different observation histories, \method{}'s chunk-level DAgger initializes each teacher rollout with pose memory accumulated along the student’s trajectory.

\section{\method{}}
\label{sec:method}

As shown in Fig.~\ref{fig:mechanisms}, \method{} uses a teacher--student framework.
The teacher policy learns to perform the task using object poses provided by the simulator.
The student policy learns to imitate the teacher using only onboard RGB images and robot state.
We deploy the student policy on the real robot.

We first reconstruct the real-world task environment in simulation (Sec.~\ref{sec:sim}).
Training then proceeds in three stages.
First, we run agent-generated programs in simulation and use intermediate states and action sequences from successful runs as training scaffolds (Sec.~\ref{sec:scaffolds}).
Next, we train the teacher policy using RL, with the program scaffolds guiding its exploration (Sec.~\ref{sec:teacher}).
Finally, we train the student policy through policy distillation (Sec.~\ref{sec:distill}).

\subsection{Real-to-Sim Reconstruction}
\label{sec:sim}
\begin{figure}[t]
  \centering
  \includegraphics[width=\linewidth]{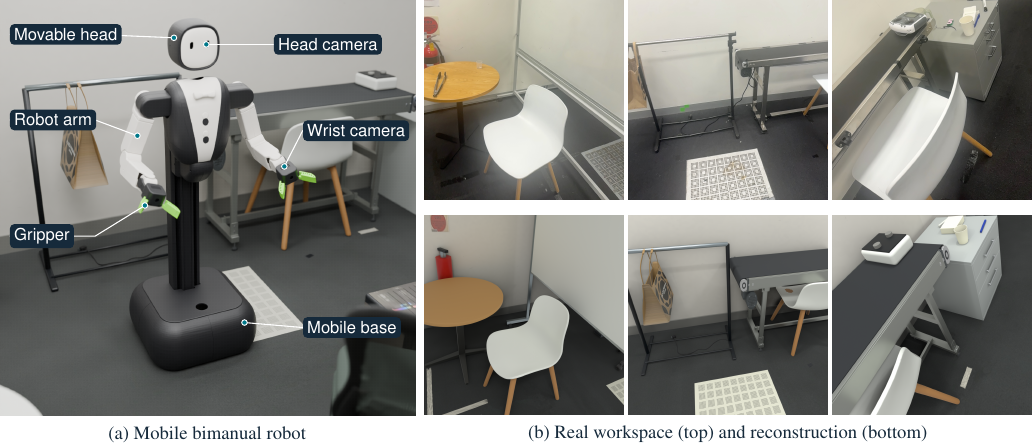}
  \caption{\textbf{Robot and workspace.} (a) Robot and cameras. (b) Matched iPhone images (top) and simulated views (bottom).}
  \label{fig:real_to_sim}
\end{figure}

\phead{Robot platform.}
We use a mobile bimanual robot equipped with a mobile base, two arms with grippers, and a movable head (Fig.~\ref{fig:real_to_sim}(a)).
Cameras mounted on the head and wrists provide visual observations.

\phead{Scene reconstruction.}
To transfer manipulation skills from simulation to real robots, we aim to reproduce both physical interactions and visual observations in simulation.
We use LiteReality-Agent~\cite{huang2026literealityagent} to reconstruct the geometry and appearance of the workspace from RGB-D images of the real scene.
For task objects, we build visual and collision models from photographs and physical measurements or adapt existing assets.
We place the robot and task objects in the reconstructed scene and use calibrated camera parameters to render onboard images.
Figure~\ref{fig:real_to_sim}(b) compares the real and reconstructed environments from matching viewpoints.

\phead{Robot dynamics calibration.}
We calibrate the simulated robot using measurements from the real robot so that both respond similarly to the same commands.
For the arms, we move each joint back and forth at different speeds and replay the same commands in simulation.
We fit the M1 model from Better Actuator Models (BAM)~\cite{duclusaud2025extended} to reduce the error between simulated and measured joint trajectories.
We also use real measurements to calibrate how the head turns, how the grippers open, close, and grasp objects, and how the mobile base moves and turns.
To account for remaining differences between simulation and reality, we randomize these parameters during training within ranges determined by our measurements.

\subsection{Training Scaffolds from Agent-Generated Programs}
\label{sec:scaffolds}
\noindent\textbf{Program synthesis.}
Given a task description and its success criterion, we use a coding agent to write a control program that completes the task in simulation.
The agent can access privileged information, such as precise 6-DoF object poses.
In this work, we adopt Graph-as-Policy (GaP)~\cite{chen2026gap} to decompose the task into subgoals and organize the corresponding control code as a graph.
The agent executes the program in simulation and revises it based on the results.
Since we use successful executions of the program to guide RL, the agent only needs to specify how to complete the task when execution proceeds as planned.
We collect a set $\mathcal{T}$ of successful trajectories by running the program from different initial states (Fig.~\ref{fig:mechanisms}(a)). Each trajectory $\xi=(s_0,a_0,\ldots,s_{T-1},a_{T-1},s_T)$ records simulator states $s_t$ and program actions $a_t$ over $T$ steps.

\phead{Trajectory collection.}
We generate initial simulator states $s$ by varying the positions and orientations of task-relevant objects.
To cover a wide range of feasible initial states, we divide the space of initial object poses into grid cells.
For a candidate state $s$, let $n_{\mathcal{T}}(s)$ count the trajectories in $\mathcal{T}$ that start in the same cell as $s$.
Let $d_{\mathcal{T}}(s)$ denote the minimum distance in normalized pose space from $s$ to the start of any trajectory in $\mathcal{T}$.
We prioritize initial states that satisfy either condition:
\begin{equation}
  n_{\mathcal{T}}(s)=0 \lor d_{\mathcal{T}}(s)>\tau,
  \label{eq:coverage}
\end{equation}
where $\tau$ is a distance threshold.
We run the program in simulation from each sampled state and add each successful trajectory $\xi$ to $\mathcal{T}$.
As $\mathcal{T}$ grows, sampling shifts toward regions with fewer nearby successful starts.

\phead{Restart states and guided actions.}
When training always starts from the beginning of a task, the policy must complete the earlier stages before it can explore later ones.
Failures in the earlier stages therefore limit opportunities to learn the remaining steps.
We collect intermediate states $s_t$ from successful trajectories $\xi\in\mathcal{T}$ to form a set of restart states $R$, allowing training to begin at different stages of the task.
To guide exploration from each restart state, we retain the next $H$ actions from the same trajectory,
\begin{equation}
  G(s_t)=(a_t,a_{t+1},\ldots,a_{t+H-1}),\quad s_t\in R.
  \label{eq:guided_actions}
\end{equation}
For example, training can start with an object already grasped.
The robot can then execute the scripted lifting actions before the policy takes over to learn how to transport the object.

\begin{figure}[t!]
  \centering
  \includegraphics[width=\linewidth,trim=4 1 4 117,clip]{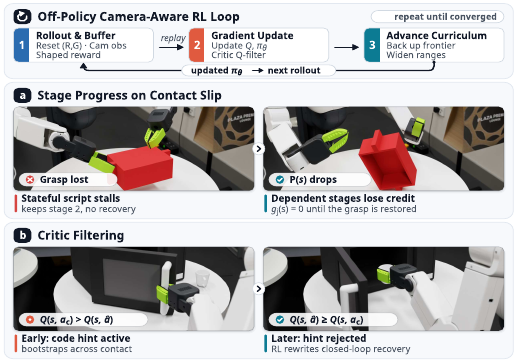}
  \caption{\textbf{Critic filtering.} The teacher imitates the program action only when the critic ranks it higher (left).}
  \label{fig:method_mech}
\end{figure}

\subsection{Camera-Aware RL Teacher}
\label{sec:teacher}

\noindent\textbf{Training objective.}
We train the teacher to complete the task while avoiding forbidden contact.
For example, when grasping an object on a table, the gripper must touch the object, but the arm should avoid hitting the table.
We also encourage the teacher to point the head camera toward task-relevant objects so that the student can use their positions in the images to imitate the teacher.
At time step $t$, the reward $r_t$ is defined as
\begin{equation}
r_t =
\begin{cases}
(1-\delta_t)m_{\mathrm{gaze}}, & \text{on task completion},\\
0, & \text{otherwise}.
\end{cases}
\label{eq:reward}
\end{equation}
The factor $m_{\mathrm{gaze}}$ scales the success reward based on camera orientation and head rotation throughout the episode. It encourages the teacher to keep the camera pointed toward task-relevant objects without turning the head too far to either side.
When the distance between two bodies that must avoid contact falls below a specified threshold, the penalty $\delta_t$ increases as the distance decreases.
If forbidden contact occurs, we immediately end the episode with zero reward, even if the task is completed at the same step.

\phead{Reverse-forward curriculum.}
Since the teacher receives a positive reward only upon task completion, we first train it to complete the final steps of a task and gradually increase the number of steps it must complete independently.
For each successful trajectory $\xi\in\mathcal T$, we initially select a restart state $s_t\in R$ close to the terminal state $s_T$.
As the teacher's success rate without program guidance improves, we gradually decrease $t$ until the teacher starts from the initial state $s_0$ (Fig.~\ref{fig:mechanisms}(b)).
We then prioritize initial configurations on which the teacher has lower success rates.

Even when starting from intermediate states, the teacher may require extensive exploration to learn precise actions such as grasping and insertion.
To accelerate learning, we use program guidance with probability $p$ on eligible reverse rollouts.
We execute the first $h$ actions of $G(s_t)$ in Eq.~\eqref{eq:guided_actions}, where $h$ is sampled uniformly from the integers $1$ to $H$.
The teacher then takes over to complete the task.
Without guidance, the teacher controls the robot independently from $s_t$.

When restarting from a demonstration, we restore the robot and object states and preserve object dimensions to maintain existing contacts.
Physical parameters such as mass and friction may vary during training, so the same actions can produce different outcomes.
We therefore store the actual state transitions resulting from both program and teacher actions in a replay buffer, regardless of whether the episode succeeds or fails.
We label each action by its source and write the replay buffer in simplified form as
\begin{equation}
\begin{aligned}
\mathcal B &= \{(s_i,a_i,r_i,s'_i,b_i)\}_{i=1}^{N},\\
\mathcal B_{\mathrm{guide}} &= \{(s_i,a_i,r_i,s'_i,b_i)\in\mathcal B\mid b_i=1\}.
\end{aligned}
\label{eq:replay}
\end{equation}
Here, $N$ denotes the number of stored transitions, and $s_i$, $a_i$, $r_i$, and $s'_i$ denote the current state, executed action, reward, and next state, respectively.
For both program and teacher actions, we compute $r_i$ using Eq.~\eqref{eq:reward}.
We set $b_i=1$ for program actions and $b_i=0$ for teacher actions.
Thus, $\mathcal B_{\mathrm{guide}}$ contains all transitions generated by program actions.

\phead{Actor--critic training with selective imitation.}
Since the teacher receives a positive reward only upon task completion, the immediate reward rarely indicates whether an individual action helps complete the task.
We therefore use FlashSAC~\cite{kim2026flashsac}, an actor--critic algorithm, to train the teacher using transitions from the replay buffer $\mathcal B$ in Eq.~\eqref{eq:replay}.
The actor $\pi_\theta$ generates robot actions from the current observation, while the critic $Q$ estimates the expected cumulative reward of taking an action in a given state.
These estimates guide the actor toward better actions and help determine which program actions are worth imitating.

\par\noindent\emph{Critic update.}
The expected return of an action tells us how much reward we can expect to accumulate, on average, by taking that action and then following the current policy.
For example, grasping an object may yield no immediate reward but can still be valuable if it makes task completion more likely.

To estimate the return of action $a_t$ in state $s_t$, we combine the rewards observed over the next $n$ steps with the estimated return from the resulting state.
Since the teacher receives a positive reward only upon task completion, Eq.~\eqref{eq:reward} alone does not penalize near collisions earlier in the episode.
We therefore use the same contact penalty $\delta_i$ at each step $i$ to reduce the weight of future rewards as the robot approaches forbidden contact.
We compute the critic's $n$-step target $y_t$ by working backward from step $t+n$,
\begin{equation}
y_i=r_i+\gamma(1-\delta_i)y_{i+1},\quad i=t+n-1,\ldots,t,
\label{eq:critic_target}
\end{equation}
where $r_i$ is the reward at step $i$ and $0<\gamma<1$ is the discount factor.
We initialize the recursion with $y_{t+n}=V(s_{t+n})$, the estimated remaining return from state $s_{t+n}$.
If the episode ends earlier, we start from zero at the terminal state and include the reward from the final action.

Following FlashSAC, we train two critics to predict return distributions using the same target.
For each state $s$ and action $a$, we take the lower of their expected returns as the action value $Q(s,a)$.

\par\noindent\emph{Actor update.}
We use the critic's estimates $Q(s,a)$ to train the actor to choose actions with higher expected returns. To help the actor discover better actions, we also encourage it to try different actions under the same observation.
We sample states $s_i$ and their corresponding observations $o_i^{\mathrm{act}}$ from the replay buffer $\mathcal B$. For each observation, we draw an action $a$ from the current actor $\pi_\theta$. We maximize the RL objective
\begin{equation}
\begin{aligned}
\mathcal J_{\mathrm{RL}} &= \mathbb E[Q(s_i,a)+\alpha\mathcal H_i],\\
\mathcal H_i &= -\mathbb E_{a\sim\pi_\theta(\cdot\mid o_i^{\mathrm{act}})}
[\log\pi_\theta(a\mid o_i^{\mathrm{act}})].
\end{aligned}
\label{eq:actor}
\end{equation}
Here, $\pi_\theta(a\mid o_i^{\mathrm{act}})$ is the probability density of action $a$ given the observation. The entropy $\mathcal H_i$ measures how widely the actor's actions vary for that observation. The first term rewards actions with higher estimated returns. The second encourages exploration, with $\alpha$ controlling its weight.

To accelerate learning, we also train the actor to imitate program actions from $\mathcal B_{\mathrm{guide}}$. However, these actions may become less effective as physical parameters vary, and the actor may discover better actions through exploration.
We therefore use a Q-filter~\cite{nair2018overcoming} to compare the recorded program action $a_i$ with the actor's mean action $\hat a_i$ for observation $o_i^{\mathrm{act}}$. We apply the imitation loss only when the critic assigns a higher value to the program action in the same state (Fig.~\ref{fig:method_mech}).
\begin{equation}
\ell_i=\begin{cases}
\frac{1}{D}\|\hat a_i-a_i\|_2^2, & Q(s_i,a_i)>Q(s_i,\hat a_i),\\
0, & \text{otherwise}.
\end{cases}
\label{eq:guide}
\end{equation}
Here, $D$ is the number of action components. We subtract a weighted mean of $\ell_i$ over sampled program transitions from the objective in Eq.~\eqref{eq:actor}. Once the critic rates the actor's action at least as highly as the program action, the actor can improve further without being penalized for deviating from that action.

\phead{Domain randomization.}
Despite the reconstruction and calibration described in Sec.~\ref{sec:sim}, differences remain between simulation and the real world.
To help the teacher adapt to these differences, we randomize object dimensions, mass, and friction during training.
We also vary robot motion and delays based on real-robot measurements and apply external forces to the robot or task objects to help the teacher learn to recover from disturbances.

Large variations can make exploration difficult early in training.
We therefore use automatic domain randomization (ADR)~\cite{akkaya2019rubiks} to gradually expand the range of each parameter.
To determine whether we can expand a range further, we test whether the teacher can still complete the task at the limits of that range.
We set the parameter to its current upper or lower bound while sampling the remaining parameters from their respective ranges.
We then adjust each bound independently based on the teacher's success rate.

Let $d_j$ denote the distance between the $j$-th bound and the corresponding parameter's original value, and let $p_j$ denote the teacher's success rate at that bound.
We update $d_j$ as follows:
\begin{equation}
d_j\leftarrow
\begin{cases}
d_j+\Delta_j, & p_j>p_{\mathrm{high}},\\
d_j-\Delta_j, & p_j<p_{\mathrm{low}},\\
d_j, & \text{otherwise}.
\end{cases}
\label{eq:adr}
\end{equation}
Here, $\Delta_j$ is the adjustment step size, and $p_{\mathrm{high}}$ and $p_{\mathrm{low}}$ are the success rate thresholds for expanding and shrinking the range, respectively.

\phead{Camera-aware observations.}
In simulation, the teacher can access privileged information, such as the precise 6-DoF poses of objects, even when these objects are outside the cameras' fields of view.
However, if the teacher relies on information unavailable to the student, the student may struggle to predict the teacher's actions from onboard images.
We therefore restrict the actor's access to object poses based on what the onboard cameras can observe.
Since the critic only evaluates actions during training, we allow it to access the full simulator state $s_t$~\cite{pinto2018asymmetric}.

Specifically, we determine whether each object is visible by checking the fields of view of the onboard cameras and accounting for occlusions.
When an object is visible, we add random noise and slowly varying biases to its true pose to simulate visual estimation errors.
During brief occlusions, we retain the last observed pose so that the teacher can continue the task.
Since objects may move while occluded, we discard their pose estimates after a fixed number of steps without observation.

The actor's observation $o_t^{\mathrm{act}}$ thus consists of the robot's own state and the available object pose estimates (Fig.~\ref{fig:mechanisms}(b)).
Together with the camera orientation reward $m_{\mathrm{gaze}}$ in Eq.~\eqref{eq:reward}, these observation constraints encourage the teacher to keep task-relevant objects in view, making its actions easier for the student to predict from onboard images.

\begin{figure*}[t]
  \centering
  \includegraphics[width=\linewidth]{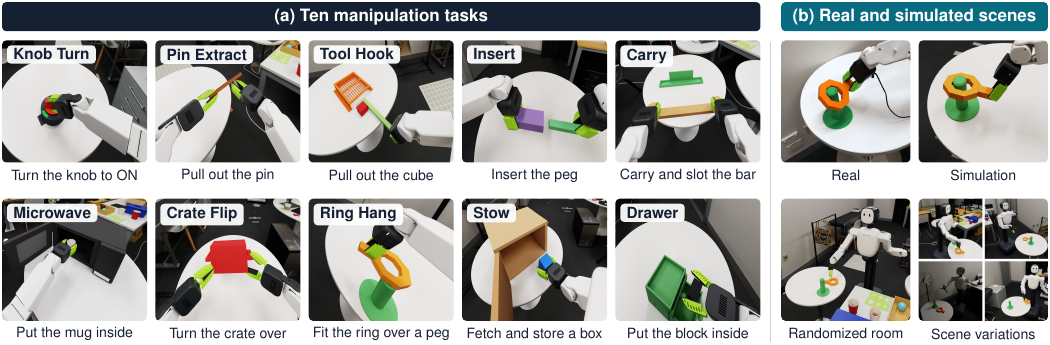}
  \caption{\textbf{Tasks and scenes.} (a) Head camera views of the ten tasks. (b) Real and reconstructed Ring Hang scenes (top) and simulation variations (bottom).}
  \label{fig:benchmark_scaling}
\end{figure*}

\subsection{Distillation to a Visuomotor Policy}
\label{sec:distill}

\noindent\textbf{Learning from teacher demonstrations.}
Although we restrict the teacher's access to object information, it still relies on object poses provided by the simulator. To transfer the learned manipulation skills to real robots, we train a student policy to predict the teacher's actions using only onboard camera images and robot state.

To generate demonstrations for the student, we let the trained teacher perform the task in simulation under different initial configurations and physical conditions.
We retain trajectories that satisfy the task success criterion and record the simulator states and teacher actions at each time step.
We then replay these trajectories in simulation to render RGB images from the head and wrist cameras.
To account for camera calibration errors, we randomize the orientations of all cameras and the positions of the wrist cameras during rendering.
During student training, we also randomly adjust image brightness and contrast to account for differences between simulated and real images.

At each time step $t$, we combine the onboard images and robot state into the student observation $o_t^{\mathrm{stu}}$ and pair it with the next $L$ actions taken by the teacher. This gives the demonstration dataset
\begin{equation}
  \mathcal D_{\mathrm{BC}}=\{(o_t^{\mathrm{stu}},\mathbf a_t)\},\quad
  \mathbf a_t=(a_t,\ldots,a_{t+L-1}).
  \label{eq:bc_data}
\end{equation}
We use behavior cloning (BC) to train the initial student policy (\emph{RL-BC}) to predict the teacher's action sequences by minimizing the prediction error,
\begin{equation}
  \phi_0=\arg\min_\phi\mathbb E_{\mathcal D_{\mathrm{BC}}}
  [\ell(\pi_\phi(o_t^{\mathrm{stu}}),\mathbf a_t)].
  \label{eq:bc}
\end{equation}
Here, $\pi_\phi$ denotes the student policy with parameters $\phi$, $\phi_0$ denotes the parameters obtained after initial training, and $\ell$ measures the prediction error between the student's and teacher's action sequences.

\phead{Learning from student mistakes.}
A student trained only on successful teacher demonstrations may struggle to recover from its own mistakes. For example, if the student misses a grasp, the original demonstrations may not show how to grasp the object again.
We therefore use DAgger to let the student execute the task independently in simulation while the teacher demonstrates how to proceed from states visited by the student (Fig.~\ref{fig:mechanisms}(c)).
Whenever the student predicts its next $L$ actions, the teacher independently generates an action sequence $\mathbf{a}_t^{\mathrm{tea}}$ of the same length from the same state.
The student continues to execute its own actions, while the teacher's sequence serves as the training target for the student's observation $o_t^{\mathrm{stu}}$.

As described in Sec.~\ref{sec:teacher} (\emph{Camera-aware observations}), the teacher relies on previously observed object poses during brief occlusions.
We therefore track the last observed position and orientation of each object along the student's trajectory and provide this information to the teacher when generating action sequences.
At iteration $k$, we add the newly collected observation--action pairs to the existing dataset:
\begin{equation}
  \mathcal{D}_{k+1}=\mathcal{D}_k\cup
  \left\{(o_t^{\mathrm{stu}},\mathbf{a}_t^{\mathrm{tea}})\right\}_{t\in\mathcal{I}_k},
  \label{eq:dagger}
\end{equation}
where $\mathcal{D}_0=\mathcal{D}_{\mathrm{BC}}$ and $\mathcal{I}_k$ denotes the set of time steps at which the student predicts action sequences during iteration $k$.
We further train the student on $\mathcal{D}_{k+1}$ using the objective in Eq.~(\ref{eq:bc}) to predict the teacher's actions from its own observations.
After training, the student can perform the task independently using only onboard images and robot state.

\section{Experiments}
\label{sec:experiments}

\noindent Our experiments in simulation and on a real robot address six research questions.
\textbf{RQ1.}~Compared with a single demonstration, how do program demonstrations from different initial configurations help the teacher learn?
\textbf{RQ2.}~How do program scaffolds affect learning speed and final performance across reinforcement learning algorithms?
\textbf{RQ3.}~Can the teacher learn manipulation skills that surpass those of the original programs?
\textbf{RQ4.}~Does accounting for camera visibility during teacher training improve behavior cloning on tasks where targets can leave view?
\textbf{RQ5.}~Does learning from corrective demonstrations improve student performance?
\textbf{RQ6.}~How well do the learned manipulation skills transfer zero-shot to a real robot?

\phead{Experimental setup.} We evaluate \method{} on ten simulated manipulation tasks (Fig.~\ref{fig:benchmark_scaling}(a)), drawing on task designs and success criteria from prior work~\cite{zhu2020robosuite,liu2023libero,tao2025maniskill3,nasiriany2024robocasa,chen2025robotwin2,zhao2023act,chen2026gap}.
These tasks cover tool use, precise assembly, bimanual coordination, and mobile manipulation.
We build the scenes in MuJoCo, simulate robot and object dynamics with MuJoCo Warp, and render onboard RGB images in Isaac Sim using calibrated camera parameters.
For each task, we vary the initial positions and orientations of objects (Fig.~\ref{fig:benchmark_scaling}(b)) and determine success based on the physical state of the scene.
For example, in Microwave, the mug must remain inside the microwave with the door closed and the gripper clear of the mug for at least 0.5~s.

\subsection{RQ1. Demonstrations from Different Initial Configurations}
\label{sec:exp_coverage}

\phead{Experimental protocol.}
We compare a single demonstration from the default initial configuration (\emph{Single}) against the full set of program-generated demonstrations sampled across initial configurations (\emph{Full}) on Ring Hang and Tool Hook (Table~\ref{tab:exp_coverage}). We train each variant for 6,000 iterations per task, measure steps to 80\% success as in Sec.~\ref{sec:exp_scaffolds}, and test each teacher under physical randomization on the same 1,024 initial configurations per task.

\begin{table}[t!]
  \centering
  \tabletitle{\textbf{Single vs.\ multiple program demonstrations.} Steps to 80\% training success and test success (\%) under physical randomization.}
  \label{tab:exp_coverage}
  \setlength{\tabcolsep}{2pt}
  \begin{tabular*}{\columnwidth}{@{\extracolsep{\fill}}lccccc@{}}
    \toprule
    & \multicolumn{2}{c}{Single (1 demo)} & \multicolumn{3}{c}{Full} \\
    \cmidrule(lr){2-3}\cmidrule(lr){4-6}
    Task & Steps & Success & Demos & Steps & Success \\
    \midrule
    Ring Hang & \numcell{$>$786M}{459M} & \numcell{00.0}{94.7} & \numcell{175}{85} & \numcell{265M}{168M} & \numcell{00.0}{98.6} \\
    Tool Hook & \numcell{$>$786M}{$>$786M} & \numcell{00.0}{0.0} & \numcell{175}{175} & \numcell{265M}{265M} & \numcell{00.0}{97.9} \\
    \bottomrule
  \end{tabular*}
\end{table}

\phead{Results.}
Using multiple demonstrations speeds up learning on Ring Hang and enables the teacher to solve Tool Hook within the training budget (Table~\ref{tab:exp_coverage}).
Changes in the initial positions and orientations of objects can change the actions needed to complete the same task.
A single demonstration provides restart states and guided actions along only one successful trajectory, leaving the teacher to explore how to complete the task from other initial configurations.
By running the program from different initial configurations, we provide the teacher with a wider range of restart states and corresponding actions, reducing the need to discover these actions through trial and error.\looseness=-1

\subsection{RQ2. How Effective Are Program Scaffolds?}
\label{sec:exp_scaffolds}

\phead{Experimental protocol.}
We compare \method{} with four alternatives on Tool Hook and Carry (Table~\ref{tab:same_parent_ablations}).
We train from scratch (\emph{RL from Scratch}), use demonstrations only to restart training episodes (\emph{Restart Only}), combine these restarts with equal sampling from program demonstrations and teacher interactions (\emph{Restart + RLPD})~\cite{ball2023rlpd}, or remove the Q-filter from \method{} (\emph{\method{} w/o Q-filter}).
On Tool Hook and Ring Hang, we also compare FlashSAC and FastTD3 with and without \method{} (Table~\ref{tab:cross_algorithm}).

We train for 6,000 iterations per task, except for Carry, where we train for 15,000.
We measure learning speed by the number of simulation steps until the teacher first reaches 80\% success from task initial states without program guidance.
For each task, we use the same 1,024 held-out initial configurations to evaluate all methods under calibrated physical parameters (Nominal) and physical randomization (Randomized).
We report task success (Win) and contact violation (CV) rates.

\begin{table}[t!]
  \centering
  \tabletitle{\textbf{Program scaffold ablations and baselines.} Restart + RLPD uses a different reward calculation from \method{}. Steps are counted until 80\% training success. $>$ marks runs that did not reach this threshold. Test entries show Win/CV (\%).}
  \label{tab:same_parent_ablations}
  \small
  \setlength{\tabcolsep}{1.5pt}
  \begin{tabular*}{\columnwidth}{@{\extracolsep{\fill}}llccc@{}}
    \toprule
    Task & Method & Steps $\downarrow$ & Nominal & Randomized \\
    \midrule
    Tool Hook & RL from Scratch & \numcell{$>$1,966M}{$>$786M} & \tworates{0.0}{0.5} & \tworates{0.0}{43.1} \\
     & Restart Only & \numcell{$>$1,966M}{299M} & \tworates{99.4}{0.2} & \tworates{97.5}{1.7} \\
     & Restart + RLPD & \numcell{$>$1,966M}{359M} & \tworates{96.7}{2.5} & \tworates{90.4}{5.6} \\
     & \method{} w/o Q-filter & \numcell{$>$1,966M}{\textbf{236M}} & \tworates{99.5}{0.3} & \tworates{97.5}{1.9} \\
     & \method{} & \numcell{$>$1,966M}{265M} & \tworates{98.9}{0.3} & \textbf{\tworates{97.9}{1.2}} \\
    \midrule
    Carry & RL from Scratch & \numcell{$>$1,966M}{$>$1,966M} & \tworates{0.0}{2.1} & \tworates{0.0}{42.2} \\
     & Restart Only & \numcell{$>$1,966M}{$>$1,966M} & \tworates{90.0}{6.1} & \tworates{78.8}{11.1} \\
     & Restart + RLPD & \numcell{$>$1,966M}{$>$1,966M} & \tworates{52.1}{46.3} & \tworates{27.1}{67.1} \\
     & \method{} w/o Q-filter & \numcell{$>$1,966M}{1,001M} & \tworates{94.0}{5.6} & \tworates{89.1}{9.8} \\
     & \method{} & \numcell{$>$1,966M}{\textbf{718M}} & \tworates{93.1}{5.9} & \textbf{\tworates{91.6}{6.9}} \\
    \bottomrule
  \end{tabular*}\par\smallskip
\end{table}

\phead{Results.}
Training from scratch yields no successful test trials on either task (Table~\ref{tab:same_parent_ablations}).
On Carry, restarting from intermediate demonstration states allows the teacher to explore different stages of the task, but it must still discover the actions needed to complete each stage.
Program guidance provides examples of these actions and accelerates learning.
However, as physical parameters such as object mass and friction vary, the original program actions may become less effective.
The Q-filter allows the teacher to stop imitating these actions once it discovers alternatives with higher expected returns.
With the Q-filter, the teacher learns faster and makes fewer contact violations under physical randomization.
Figure~\ref{fig:learning_curves}(a) illustrates how the programs serve as temporary scaffolds. On Ring Hang, Pin Extract, and Carry, the share of program actions in training batches falls as training progresses, while the teachers achieve high success rates without guidance by the end of training.

Without program scaffolds, neither FlashSAC nor FastTD3 solves Tool Hook or Ring Hang within the training budget (Table~\ref{tab:cross_algorithm}).
With \method{}, both algorithms learn to complete both tasks.
Although FlashSAC reaches 80\% training success in fewer simulation steps, the results with FastTD3 show that the benefits of program scaffolds extend beyond FlashSAC.

\begin{table}[t!]
  \centering
  \tabletitle{\textbf{Program scaffolds with FlashSAC and FastTD3.} Metrics and test conditions follow Table~\ref{tab:same_parent_ablations}.}
  \label{tab:cross_algorithm}
  \small
  \setlength{\tabcolsep}{2pt}
  \begin{tabular*}{\columnwidth}{@{\extracolsep{\fill}}llcccc@{}}
    \toprule
    Task & Algorithm & CodeScaff & Steps $\downarrow$ & Nominal & Randomized \\
    \midrule
    Tool Hook & FlashSAC & No & \numcell{$>$786M}{$>$786M} & \tworates{0.0}{0.5} & \tworates{0.0}{43.1} \\
     & FlashSAC & Yes & \numcell{$>$786M}{\textbf{265M}} & \textbf{\tworates{98.9}{0.3}} & \textbf{\tworates{97.9}{1.2}} \\
     & FastTD3 & No & \numcell{$>$786M}{$>$786M} & \tworates{0.0}{0.0} & \tworates{0.0}{41.5} \\
     & FastTD3 & Yes & \numcell{$>$786M}{611M} & \tworates{91.1}{1.2} & \tworates{68.4}{7.1} \\
    \midrule
    Ring Hang & FlashSAC & No & \numcell{$>$786M}{$>$786M} & \tworates{0.0}{0.2} & \tworates{0.0}{28.2} \\
     & FlashSAC & Yes & \numcell{$>$786M}{\textbf{168M}} & \textbf{\tworates{99.6}{0.1}} & \textbf{\tworates{98.6}{1.0}} \\
     & FastTD3 & No & \numcell{$>$786M}{$>$786M} & \tworates{0.0}{0.0} & \tworates{0.0}{23.3} \\
     & FastTD3 & Yes & \numcell{$>$786M}{351M} & \tworates{98.2}{0.3} & \tworates{96.8}{0.8} \\
    \bottomrule
  \end{tabular*}\par\smallskip
\end{table}

\subsection{RQ3. Learning Beyond Agent-Written Programs}
\label{sec:exp_teacher}

\phead{Experimental protocol.}
Across all ten tasks, we compare the trained teachers with the GaP programs that generated their demonstrations, following the evaluation protocol in Sec.~\ref{sec:exp_scaffolds}.
To rule out object pose estimation errors, we provide GaP with exact object poses from the simulator.
To assess how both methods respond to disturbances, we also report success rates for randomized trials with at least one disturbance on Ring Hang, Pin Extract, and Carry.
We perturb arm actions and apply external forces to the manipulated objects every two seconds on average.
The disturbance magnitude halves every 0.1 seconds.
We scale the forces with object mass so that the acceleration due to the applied force is at most approximately $1.22\,\mathrm{m/s^2}$.

\begin{table}[t!]
  \centering
  \tabletitle{\textbf{GaP and learned teachers.} Win/CV (\%) across ten tasks. GaP receives exact object poses.}
  \label{tab:unified_10task}
  \small
  \setlength{\tabcolsep}{1pt}
  \begin{tabular*}{\columnwidth}{@{\extracolsep{\fill}}lcccc@{}}
    \toprule
    & \multicolumn{2}{c}{Nominal} & \multicolumn{2}{c}{Randomized} \\
    \cmidrule(lr){2-3}\cmidrule(lr){4-5}
    Task & GaP & Ours & GaP & Ours \\
    \midrule
    Knob Turn & \rates{73.4}{5.8} & \rates{100.0}{0.0} & \rates{60.4}{6.8} & \rates{100.0}{0.0} \\
    Pin Extract & \rates{67.5}{10.1} & \rates{98.7}{0.3} & \rates{44.4}{19.6} & \rates{97.6}{1.3} \\
    Tool Hook & \rates{70.6}{27.8} & \rates{98.9}{0.3} & \rates{22.9}{34.8} & \rates{97.9}{1.2} \\
    Insert & \rates{51.1}{11.7} & \rates{100.0}{0.0} & \rates{8.2}{47.4} & \rates{98.2}{1.1} \\
    Carry & \rates{33.9}{65.3} & \rates{93.1}{5.9} & \rates{31.3}{66.4} & \rates{91.6}{6.9} \\
    Microwave & \rates{33.5}{23.4} & \rates{99.7}{0.0} & \rates{14.8}{24.7} & \rates{98.1}{1.6} \\
    Crate Flip & \rates{40.6}{4.2} & \rates{100.0}{0.0} & \rates{6.1}{24.6} & \rates{99.8}{0.1} \\
    Ring Hang & \rates{39.0}{0.5} & \rates{99.6}{0.1} & \rates{9.9}{6.2} & \rates{98.6}{1.0} \\
    Stow & \rates{86.2}{0.9} & \rates{100.0}{0.0} & \rates{12.1}{6.2} & \rates{99.4}{0.5} \\
    Drawer & \rates{40.0}{2.2} & \rates{87.9}{4.3} & \rates{9.1}{26.7} & \rates{77.5}{16.0} \\
    \midrule
    \textbf{Mean} & \rates{53.6}{15.2} & \rates{97.8}{1.1} & \rates{21.9}{26.3} & \rates{95.9}{3.0} \\
    \bottomrule
  \end{tabular*}\par\smallskip
\end{table}

\begin{figure}[t!]
  \centering
  \includegraphics[width=\linewidth]{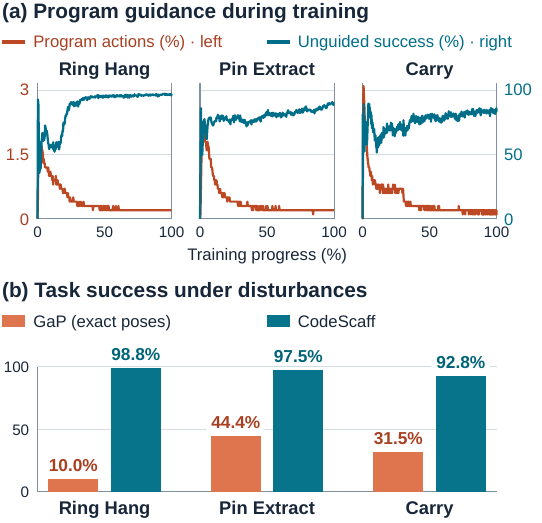}
  \caption{\textbf{Program guidance and task success.} (a) Program actions in training batches (left axis) and unguided training success (right). Unguided episodes can start partway through a demonstration. (b) Success rates in trials with at least one disturbance.}
  \label{fig:learning_curves}
\end{figure}

\begin{figure}[t!]
  \centering
  {\footnotesize\textbf{(a) Simulation}\par}
  \includegraphics[width=\linewidth]{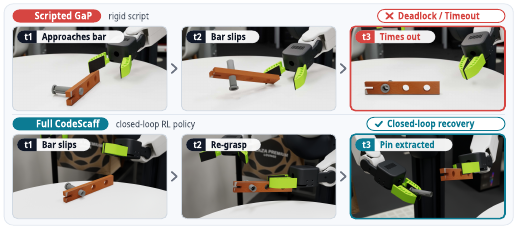}\par
  {\footnotesize\textbf{(b) Real robot}\par}
  \includegraphics[width=\linewidth]{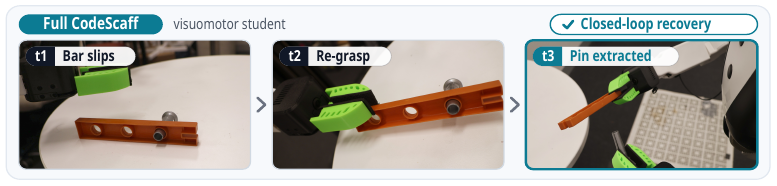}\par
  \caption{\textbf{Recovery in Pin Extract.} (a) GaP stalls after a slip. The teacher recovers. (b) The student regrasps the bar and extracts the pin.}
  \label{fig:slip_recovery}
\end{figure}

\phead{Results.}
Even though GaP receives exact object poses, the teachers achieve higher success rates on every task, and their average success rate drops less under physical randomization (Table~\ref{tab:unified_10task}).
The original programs can struggle when execution deviates from the plan in ways the coding agent did not anticipate.
By interacting with the simulator, the teachers learn how to recover from such deviations, which helps explain their higher success rates.
On all three tasks in Fig.~\ref{fig:learning_curves}(b), the teachers achieve higher success rates than GaP in trials with external disturbances.
For example, in Pin Extract, the program stalls when the bar slips from the gripper, but the teacher grasps the bar again and extracts the pin (Fig.~\ref{fig:slip_recovery}(a)).

\subsection{RQ4. Camera Visibility During Teacher Training}
\label{sec:exp_visibility}

\begin{figure}[t]
  \centering
  \includegraphics[width=\linewidth]{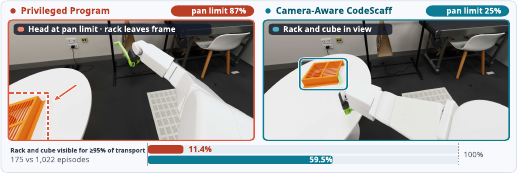}
  \caption{\textbf{Target visibility in Tool Hook.} GaP loses sight of the rack at the head rotation limit. \method{} keeps both targets in view.}
  \label{fig:gaze_compare}
\end{figure}

\begin{table}[t!]
  \centering
  \tabletitle{\textbf{Camera visibility and behavior cloning.} Student success (\%) under physical randomization.}
  \label{tab:camera_visibility}
  \setlength{\tabcolsep}{2pt}
  \begin{tabular*}{\columnwidth}{@{\extracolsep{\fill}}lcc@{}}
    \toprule
    Teacher setting & Tool Hook & Microwave \\
    \midrule
    Update poses every step, no gaze reward & \numcell{00.0}{5.5} & \numcell{00.0}{7.0} \\
    Update poses when visible, with gaze reward & \numcell{00.0}{33.6} & \numcell{00.0}{76.6} \\
    \bottomrule
  \end{tabular*}
\end{table}

\phead{Experimental protocol.}
We select two tasks in which the target can disappear from view during manipulation.
In Tool Hook, the rack can leave the head camera's field of view as the robot moves the tool (Fig.~\ref{fig:gaze_compare}).
In Microwave, the mug can become obscured as the robot places it inside the microwave.
We compare two teacher settings (Table~\ref{tab:camera_visibility}).
The first teacher receives exact object poses at every step, even when objects are hidden, and receives no reward for keeping them in view.
The second teacher updates its pose estimates only when objects are visible and receives a reward for keeping them in view.
To assess how well students can imitate each teacher, we train a separate student for each setting using behavior cloning (BC), with equal numbers of demonstrations and training updates per task.
We measure both students' success rates on the same 128 held-out trials per task under physical randomization.

\phead{Results.}
Accounting for camera visibility during teacher training improves student success on both tasks (Table~\ref{tab:camera_visibility}).
A teacher with continuous access to object poses can act on the target's position even after it leaves the cameras' fields of view.
The student cannot see the target's current position in the images, which makes the teacher's actions harder to imitate.
When we restrict pose updates to visible objects and reward the teacher for keeping them in view, the demonstration images are more likely to contain the visual cues the student needs to predict the teacher's actions.

\raggedbottom
\subsection{RQ5. Learning from Corrective Demonstrations}
\label{sec:exp_student}

\begin{table}[t!]
  \centering
  \footnotesize
  \setlength{\tabcolsep}{1.5pt}
  \tabletitle{\textbf{Learning from corrections.} Student success rates (\%) are reported in randomized / nominal order.}
  \label{tab:student_distill}
  \begin{tabular*}{\linewidth}{@{\extracolsep{\fill}}lccccc@{}}
    \toprule
    Task & Teacher & BC & DAgger & $\Delta$ (pp) & Rounds \\
    \midrule
    Pin Extract & \numcell{100.0}{97.6} & \scores{76.6}{75.0} & \scores{92.2}{93.8} & \gains{+15.6}{+18.8} & 2 \\
    Ring Hang & \numcell{100.0}{98.6} & \scores{55.5}{65.6} & \scores{85.2}{85.9} & \gains{+29.7}{+20.3} & 2 \\
    Tool Hook & \numcell{100.0}{97.9} & \scores{33.6}{15.6} & \scores{65.6}{71.9} & \gains{+32.0}{+56.3} & 2 \\
    Insert & \numcell{100.0}{98.2} & \scores{73.4}{84.4} & \scores{80.5}{93.8} & \gains{+7.1}{+9.4} & 1 \\
    Crate Flip & \numcell{100.0}{99.8} & \scores{89.8}{85.9} & \scores{99.2}{100.0} & \gains{+9.4}{+14.1} & 1 \\
    Knob Turn & \numcell{100.0}{100.0} & \scores{77.3}{84.4} & \scores{93.0}{92.2} & \gains{+15.7}{+7.8} & 1 \\
    Carry & \numcell{100.0}{91.6} & \scores{24.2}{15.6} & \scores{81.2}{79.7} & \gains{+57.0}{+64.1} & 5 \\
    Drawer & \numcell{100.0}{77.5} & \scores{24.2}{29.7} & \scores{50.0}{54.7} & \gains{+25.8}{+25.0} & 2 \\
    Microwave & \numcell{100.0}{98.1} & \scores{76.6}{96.9} & \scores{95.3}{96.9} & \gains{+18.7}{0.0} & 1 \\
    Stow & \numcell{100.0}{99.4} & \scores{75.8}{85.9} & \scores{100.0}{100.0} & \gains{+24.2}{+14.1} & 2 \\
    \textbf{Mean} & \numcell{100.0}{95.9} & \scores{60.7}{63.9} & \scores{84.2}{86.9} & \gains{+23.5}{+23.0} & -- \\
    \bottomrule
  \end{tabular*}
  \smallskip
  \begin{tabular*}{\linewidth}{@{\extracolsep{\fill}}lccc@{}}
    \toprule
    Task & BC & Matched BC & DAgger \\
    \midrule
    Ring Hang & \scores{55.5}{65.6} & \scores{57.0}{65.6} & \scores{85.2}{85.9} \\
    Tool Hook & \scores{33.6}{15.6} & \scores{49.2}{39.1} & \scores{65.6}{71.9} \\
    \bottomrule
  \end{tabular*}
\end{table}

\suppressfloats[t]
\begin{figure}[t]
  \centering
  \includegraphics[width=\linewidth]{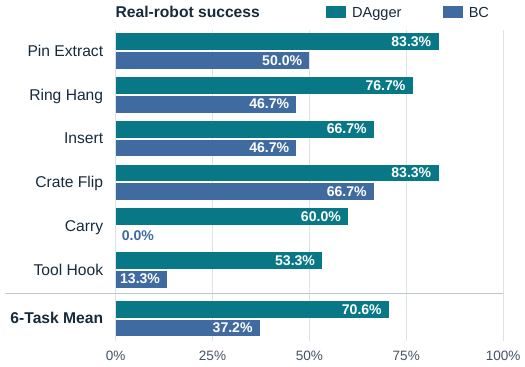}
  \caption{\textbf{Zero-shot transfer.} Real-robot success rates over 30 trials per task and method.}
  \label{fig:real_rollouts}
\end{figure}

\phead{Experimental protocol.}
We first train each student on teacher demonstrations for 30,000 updates using behavior cloning (BC).
We then run one to five rounds of DAgger, depending on the task (Table~\ref{tab:student_distill}).
In each round, the current student runs 3,072 simulation episodes (2,048 for Carry), and the teacher provides corrective actions along the student's trajectories.
We add these corrections to the accumulated training data and train a new student from the original BC weights.
As the dataset grows, we use 7,500, 10,000, 12,500, 15,000, and 20,000 updates for rounds one through five, respectively.
We use a batch size of 128 throughout.

On Ring Hang and Tool Hook, we test whether additional data alone explain the gains from DAgger by training a separate student for each task using only demonstrations from the teacher's own trajectories (\emph{Matched BC}).
For each task, we use at least as many action labels and the same number of training updates as DAgger.
We evaluate all students for a given task on the same 128 randomized and 64 nominal trials.

\phead{Results.}
Across all ten tasks, teacher corrections raise randomized mean success from 60.7\% to 84.2\% and nominal mean from 63.9\% to 86.9\% (Table~\ref{tab:student_distill}).
On Ring Hang and Tool Hook, DAgger also outperforms Matched BC under both conditions.
Student mistakes can lead to states rarely visited by a successful teacher. Collecting more teacher trajectories may therefore yield few examples of recovery. DAgger lets the teacher demonstrate how to recover directly from states the student visits.

\subsection{RQ6. Zero-Shot Transfer to the Real Robot}
\label{sec:exp_real}

\phead{Experimental protocol.}
We deploy the BC and DAgger students trained in simulation on the real robot. For each task, we run 30 trials per method from matched initial poses. We use the same success criteria as in simulation and report success rates.

\phead{Results.}
On all six tasks, students trained with teacher corrections in simulation achieved higher success rates on the real robot than students trained with BC alone (Fig.~\ref{fig:real_rollouts}).
In Pin Extract, the student on the real robot recovers like the simulated teacher, grasping the bar again after it slips and extracting the pin (Fig.~\ref{fig:slip_recovery}).

\section{Conclusion}
\label{sec:conclusion}

\method{} uses agent-written programs as temporary scaffolds for reinforcement learning.
The coding agent only needs to show how to complete a task when execution goes as planned.
By exploring from intermediate states along successful program trajectories, the teacher can also learn what to do when execution deviates from the plan.
Across all ten simulated tasks, the learned teachers outperform the original programs.
To help the student imitate these skills from camera images, we train the teacher to keep task-relevant objects in view.
Teacher corrections along the student's own trajectories help the student learn to recover from mistakes.
The resulting students transfer to a real mobile bimanual robot without further training or access to the precise object poses available in simulation.
Thus, even programs that struggle to recover from errors can help robots learn more reliable manipulation skills.

\clearpage
\flushbottom
\bibliographystyle{abbrvnat}
\begingroup
\renewcommand{\href}[2]{#2}
\bibliography{references}

\begin{thebibliography}{29}
\providecommand{\natexlab}[1]{#1}
\providecommand{\url}[1]{\texttt{#1}}
\expandafter\ifx\csname urlstyle\endcsname\relax
  \providecommand{\doi}[1]{doi: #1}\else
  \providecommand{\doi}{doi: \begingroup \urlstyle{rm}\Url}\fi

\bibitem[An et~al.(2026)An, Wang, Wang, et~al.]{an2026egopush}
B.~An, Z.~Wang, Y.~Wang, et~al.
\newblock {\href{https://arxiv.org/abs/2602.18071}{EgoPush: Egocentric Multi-Object Rearrangement for Mobile Robots via Constrained Teacher Observability}}.
\newblock arXiv:2602.18071, 2026.

\bibitem[Ball et~al.(2023)Ball, Smith, Kostrikov, and Levine]{ball2023rlpd}
P.~J. Ball, L.~Smith, I.~Kostrikov, and S.~Levine.
\newblock {Efficient Online Reinforcement Learning with Offline Data}.
\newblock In \emph{International Conference on Machine Learning}, volume 202 of \emph{Proceedings of Machine Learning Research}, pages 1577--1594, 2023.
\newblock URL \url{https://proceedings.mlr.press/v202/ball23a.html}.

\bibitem[Chen et~al.(2026{\natexlab{a}})Chen, Xie, Fu, et~al.]{chen2026gap}
K.~Chen, S.~Xie, L.~Fu, et~al.
\newblock {\href{https://ut-austin-rpl.github.io/publications/2026/11/09/chen-corl26-gap/}{GaP: A Graph-as-Policy Multi-Agent Self-Learning Harness for Variational Automation Tasks}}.
\newblock In \emph{Conference on Robot Learning}, 2026{\natexlab{a}}.

\bibitem[Chen et~al.(2026{\natexlab{b}})Chen, Chen, Chen, et~al.]{chen2025robotwin2}
T.~Chen, Z.~Chen, B.~Chen, et~al.
\newblock {\href{https://proceedings.mlr.press/v306/chen26j.html}{RoboTwin 2.0: A Scalable Data Generator and Benchmark with Strong Domain Randomization for Robust Bimanual Robotic Manipulation}}.
\newblock In \emph{International Conference on Machine Learning}, pages 13673--13699, 2026{\natexlab{b}}.

\bibitem[Choi et~al.(2026)Choi, Tao, and Christensen]{choi2026flashrfcl}
Y.~W. Choi, S.~Tao, and H.~I. Christensen.
\newblock {\href{https://www.hichristensen.com/post/2026-corl/}{FlashRFCL: Demonstration-Efficient Sparse Reward RL via Reverse-Forward Curriculum Learning in High-Throughput GPU Simulation}}.
\newblock In \emph{Conference on Robot Learning}, 2026.

\bibitem[Duclusaud et~al.(2025)Duclusaud, Passault, Padois, and Ly]{duclusaud2025extended}
M.~Duclusaud, G.~Passault, V.~Padois, and O.~Ly.
\newblock Extended friction models for the physics simulation of servo actuators.
\newblock In \emph{2025 IEEE International Conference on Robotics and Automation (ICRA)}, pages 12091--12097. IEEE, 2025.

\bibitem[Gu et~al.(2026)Gu, Chen, Cao, et~al.]{gu2026real2worlds2real}
J.~Gu, J.~Chen, X.~Cao, et~al.
\newblock {Real2Worlds2Real}: {Scaling Self-Improving Agentic Real2Sim2Real for Robot Manipulation}.
\newblock \emph{arXiv preprint arXiv:2611.31098}, 2026.

\bibitem[Huang et~al.(2026)Huang, Li, Chiu, Lyu, Zhou, Yao, Lasenby, and Wu]{huang2026literealityagent}
Z.~Huang, Y.~Li, J.~Chiu, X.~Lyu, M.~Zhou, Y.~Yao, J.~Lasenby, and S.~Wu.
\newblock {\href{https://arxiv.org/abs/2610.01863}{{LiteReality-Agent}: An Agentic System for Interactable {3D} Indoor Scene Reconstruction}}.
\newblock arXiv:2610.01863, 2026.

\bibitem[Johannink et~al.(2019)Johannink, Bahl, Nair, et~al.]{johannink2019residual}
T.~Johannink, S.~Bahl, A.~Nair, et~al.
\newblock {\href{https://doi.org/10.1109/ICRA.2019.8794127}{Residual Reinforcement Learning for Robot Control}}.
\newblock In \emph{IEEE Int. Conf. Robot. Autom.}, pages 6023--6029, 2019.

\bibitem[Kerr et~al.(2025)Kerr, Hari, Weber, et~al.]{kerr2025eyerobot}
J.~Kerr, K.~Hari, E.~Weber, et~al.
\newblock {\href{https://proceedings.mlr.press/v305/kerr25a.html}{Eye, Robot: Learning to Look to Act with a BC-RL Perception-Action Loop}}.
\newblock In \emph{Conference on Robot Learning}, pages 3647--3664, 2025.

\bibitem[Kim et~al.(2026)Kim, Lee, Park, et~al.]{kim2026flashsac}
D.~Kim, Y.~Lee, M.~Park, et~al.
\newblock {\href{https://roboticsproceedings.org/rss22/p099.html}{FlashSAC: Fast and Stable Off-Policy Reinforcement Learning for High-Dimensional Robot Control}}.
\newblock In \emph{Robotics: Science and Systems}, 2026.

\bibitem[Kim et~al.(2025)Kim, Chin, Vasudev, and Choudhury]{kim2025unrealizable}
Y.~Kim, N.~Chin, A.~Vasudev, and S.~Choudhury.
\newblock {\href{https://doi.org/10.1109/IROS60139.2025.11247406}{Distilling Realizable Students from Unrealizable Teachers}}.
\newblock In \emph{IEEE/RSJ Int. Conf. Intell. Robots Syst.}, pages 8103--8110, 2025.

\bibitem[Liang et~al.(2023)Liang, Huang, Xia, et~al.]{liang2023code}
J.~Liang, W.~Huang, F.~Xia, et~al.
\newblock {\href{https://doi.org/10.1109/ICRA48891.2023.10160591}{Code as Policies: Language Model Programs for Embodied Control}}.
\newblock In \emph{IEEE Int. Conf. Robot. Autom.}, pages 9493--9500, 2023.

\bibitem[Liu et~al.(2023)Liu, Zhu, Gao, Feng, Liu, Zhu, and Stone]{liu2023libero}
B.~Liu, Y.~Zhu, C.~Gao, Y.~Feng, Q.~Liu, Y.~Zhu, and P.~Stone.
\newblock {LIBERO: Benchmarking Knowledge Transfer for Lifelong Robot Learning}.
\newblock In \emph{Advances in Neural Information Processing Systems}, volume~36, 2023.

\bibitem[Mandlekar et~al.(2023)Mandlekar, Nasiriany, Wen, et~al.]{mandlekar2023mimicgen}
A.~Mandlekar, S.~Nasiriany, B.~Wen, et~al.
\newblock {\href{https://proceedings.mlr.press/v229/mandlekar23a.html}{MimicGen: A Data Generation System for Scalable Robot Learning using Human Demonstrations}}.
\newblock In \emph{Conference on Robot Learning}, pages 1820--1864, 2023.

\bibitem[Nair et~al.(2018)Nair, McGrew, Andrychowicz, Zaremba, and Abbeel]{nair2018overcoming}
A.~Nair, B.~McGrew, M.~Andrychowicz, W.~Zaremba, and P.~Abbeel.
\newblock {\href{https://doi.org/10.1109/ICRA.2018.8463162}{Overcoming Exploration in Reinforcement Learning with Demonstrations}}.
\newblock In \emph{IEEE Int. Conf. Robot. Autom.}, pages 6292--6299, 2018.

\bibitem[Nasiriany et~al.(2024)Nasiriany, Maddukuri, Zhang, Parikh, Lo, Joshi, Mandlekar, and Zhu]{nasiriany2024robocasa}
S.~Nasiriany, A.~Maddukuri, L.~Zhang, A.~Parikh, A.~Lo, A.~Joshi, A.~Mandlekar, and Y.~Zhu.
\newblock {RoboCasa: Large-Scale Simulation of Household Tasks for Generalist Robots}.
\newblock In \emph{Robotics: Science and Systems}, 2024.
\newblock \doi{10.15607/RSS.2024.XX.050}.

\bibitem[{OpenAI} et~al.(2019){OpenAI}, Akkaya, Andrychowicz, et~al.]{akkaya2019rubiks}
{OpenAI}, I.~Akkaya, M.~Andrychowicz, et~al.
\newblock {\href{https://arxiv.org/abs/1910.07113}{Solving Rubik's Cube with a Robot Hand}}.
\newblock arXiv:1910.07113, 2019.

\bibitem[Pinto et~al.(2018)Pinto, Andrychowicz, Welinder, Zaremba, and Abbeel]{pinto2018asymmetric}
L.~Pinto, M.~Andrychowicz, P.~Welinder, W.~Zaremba, and P.~Abbeel.
\newblock {\href{https://roboticsproceedings.org/rss14/p08.html}{Asymmetric Actor Critic for Image-Based Robot Learning}}.
\newblock In \emph{Robotics: Science and Systems}, 2018.

\bibitem[Rajeswaran et~al.(2018)Rajeswaran, Kumar, Gupta, et~al.]{rajeswaran2018dapg}
A.~Rajeswaran, V.~Kumar, A.~Gupta, et~al.
\newblock {\href{https://roboticsproceedings.org/rss14/p49.html}{Learning Complex Dexterous Manipulation with Deep Reinforcement Learning and Demonstrations}}.
\newblock In \emph{Robotics: Science and Systems}, 2018.

\bibitem[Tang and Zhi(2026)]{tang2026autointervene}
J.~Tang and W.~Zhi.
\newblock {\href{https://arxiv.org/abs/2608.07065}{AutoIntervene: Calibrated Intervention for Action-Chunking Imitation Learning Policies}}.
\newblock arXiv:2608.07065, 2026.

\bibitem[Tao et~al.(2024)Tao, Shukla, Chan, and Su]{tao2024rfcl}
S.~Tao, A.~Shukla, T.-k. Chan, and H.~Su.
\newblock {\href{https://proceedings.iclr.cc/paper_files/paper/2024/hash/cd062f8003e38f55dcb93df55b2683d6-Abstract-Conference.html}{Reverse Forward Curriculum Learning for Extreme Sample and Demo Efficiency}}.
\newblock In \emph{International Conference on Learning Representations}, 2024.

\bibitem[Tao et~al.(2025)Tao, Xiang, Shukla, et~al.]{tao2025maniskill3}
S.~Tao, F.~Xiang, A.~Shukla, et~al.
\newblock {Demonstrating GPU Parallelized Robot Simulation and Rendering for Generalizable Embodied AI with ManiSkill3}.
\newblock In \emph{Robotics: Science and Systems}, 2025.
\newblock \doi{10.15607/RSS.2025.XXI.021}.

\bibitem[{Torne Villasevil} et~al.(2024){Torne Villasevil}, Simeonov, Li, et~al.]{torne2024rialto}
M.~{Torne Villasevil}, A.~Simeonov, Z.~Li, et~al.
\newblock {\href{https://roboticsproceedings.org/rss20/p015.html}{Reconciling Reality through Simulation: A Real-to-Sim-to-Real Approach for Robust Manipulation}}.
\newblock In \emph{Robotics: Science and Systems}, 2024.

\bibitem[Uchendu et~al.(2023)Uchendu, Xiao, Lu, et~al.]{uchendu2023jsrl}
I.~Uchendu, T.~Xiao, Y.~Lu, et~al.
\newblock {\href{https://proceedings.mlr.press/v202/uchendu23a.html}{Jump-Start Reinforcement Learning}}.
\newblock In \emph{International Conference on Machine Learning}, pages 34556--34583, 2023.

\bibitem[Xu et~al.(2026)Xu, Gong, Minniti, et~al.]{xu2026expertgen}
Z.~Xu, R.~Gong, M.~V. Minniti, et~al.
\newblock {\href{https://rai-inst.com/resources/papers/expertgen-scalable-sim-to-real-expert-policy-learning-from-imperfect-behavior-priors/}{ExpertGen: Scalable Sim-to-Real Expert Policy Learning from Imperfect Behavior Priors}}.
\newblock In \emph{Conference on Robot Learning}, 2026.

\bibitem[Zhao et~al.(2023)Zhao, Kumar, Levine, and Finn]{zhao2023act}
T.~Z. Zhao, V.~Kumar, S.~Levine, and C.~Finn.
\newblock {Learning Fine-Grained Bimanual Manipulation with Low-Cost Hardware}.
\newblock In \emph{Robotics: Science and Systems}, 2023.

\bibitem[Zheng et~al.(2026)Zheng, Seenivasan, Johnson-Roberson, and Zhi]{zheng2026rewind}
G.~Zheng, S.~Seenivasan, M.~Johnson-Roberson, and W.~Zhi.
\newblock {\href{https://doi.org/10.1109/LRA.2026.3734897}{Rewind-IL: Online Failure Detection and State Respawning for Imitation Learning}}.
\newblock \emph{IEEE Robot. Autom. Lett.}, 11\penalty0 (11):\penalty0 13327--13334, 2026.

\bibitem[Zhu et~al.(2020)Zhu, Wong, Mandlekar, et~al.]{zhu2020robosuite}
Y.~Zhu, J.~Wong, A.~Mandlekar, et~al.
\newblock {robosuite: A Modular Simulation Framework and Benchmark for Robot Learning}.
\newblock \emph{arXiv preprint arXiv:2009.12293}, 2020.

\end{thebibliography}
\endgroup

\end{document}